# NeuroBlu Medication Insights Model: Expert-Reviewed LLM Pre-Annotation and Quantization for Efficient Medication Extraction from Clinical Notes

**Authors:** Deepali Kulkarni[1], Amey Girdhari[1], Padmagirisan Sai Subramanian[1], Mayowa Oyesanya[2], Leslie Way[2], Sarah Davison[2]

[1]KKT Technologies Pte. Ltd., Singapore
[2]Holmusk Technologies, Inc., NY, USA

## Abstract

**Background:** Medication information in psychiatric records, such as dose changes, reasons for change and side effects, is documented mainly as free text. Fine-tuned language models can extract it, but expert or clinician annotation time and the cost of serving large (27B-parameter) models limit their use.

**Objective:** To test whether (1) training on expert-reviewed LLM pre-annotations matches fully manual annotation at equal size, (2) more hybrid data improves extraction, and (3) FP8 and NVFP4 quantization preserve the quality of the unquantized model within a prespecified margin.

**Methods:** The NeuroBlu medication insights model is MedGemma-27B fine-tuned with the same recipe on Gold (522 manually annotated notes), Hybrid (522 notes, few-shot LLM pre-annotation with expert review) and Gold+Hybrid (2,571 notes) sets of de-identified psychiatric notes, returning an eight-field JSON medication schema. We compared entity-level F1 with paired bootstrap confidence intervals over notes on a 256-note Gold test set. The Gold+Hybrid model was served in BF16, FP8 and NVFP4 and compared on 1,133 test notes, with non-inferiority tested at a 3-point F1 margin.

**Results:** (1) Hybrid-only matched Gold-only for drug F1 (0.875 vs 0.869; +0.6, 95% CI −2.4 to +3.9) and was superior for changed drug status (0.752 vs 0.569; +18.2, CI +10.8 to +25.5) and change reasons (0.705 vs 0.482; +22.3, CI +13.8 to +30.5), with no field worse. Annotating 2,926 Hybrid notes took the same time as 778 Gold notes (3.8 times the throughput). (2) Gold+Hybrid reached a drug F1 of 0.912 and beat Gold-only on seven of eight fields, but not Hybrid-only on changed drug status or change reasons. (3) FP8 and NVFP4 cut model size from 50.31 GB to 27.03 and 16.62 GB and raised throughput 1.5 and 2.1 times. FP8 was non-inferior to BF16 on seven of eight fields (drug −0.1, CI −0.8 to +0.7); NVFP4 on four, with its largest loss on change reasons (−4.3, CI −7.7 to −1.1).

**Conclusions:** (1) Expert-reviewed LLM pre-annotation matched manual annotation at equal size, improved context-dependent fields and sped annotation. (2) More data improved the extraction fields but not changed drug status or change reasons beyond Hybrid-only. (3) FP8 preserved quality within the margin, whereas NVFP4 lost accuracy on change reasons. The main limitation is the small Gold test set (256 notes); larger independent sets are needed.

## 1. Introduction

In psychiatric care, the fullest account of a patient’s medications lives in clinical notes: which drug, at what dose and frequency, whether it was increased, switched, or stopped, why, and what side effects were attributed to it. This detail drives research on treatment persistence and tolerability, but structured EHR fields capture only part of it (Chaturvedi et al., 2020; Newby et al., 2024).

Two costs limit how widely LLM-based extraction can be used. The first is annotation cost: fine-tuning needs expert-labeled notes, and psychiatric notes are long, with change events and side effects present in a minority of drug mentions. The second is serving cost: a 27B-parameter model in bf16 needs about 50 GB of GPU memory just for the weights, which restricts throughput when millions of notes must be processed inside a secure environment. LLM pre-annotation, in which a model drafts labels that experts review and correct, is a common way to cut annotation cost, and post-training quantization (FP8, NVFP4) is a common way to cut serving cost. Whether either preserves extraction quality on clinical text has been tested rarely, and seldom with paired statistics and a prespecified margin.

NeuroBlu™ is a neuropsychiatric real-world data platform that, alongside structured EHR data, provides outputs derived from clinical text by natural language processing. Its fine-tuned transformer-based models extract clinical features of depressive disorders, such as anhedonia and suicidal ideation (Kulkarni et al., 2024; Vance et al., 2025), as well as symptoms of psychotic disorders, and are currently available for more than 2.6 million patients. The NeuroBlu Medication Insights model described here is a large language model that extends these outputs to medication information. For each drug mentioned, it extracts the dosage, route, frequency, temporal status, changes in treatment status and reasons for change, and side effects.

We address three objectives:

**Label quality.** Does training on expert-reviewed LLM pre-annotations (Hybrid-only) match training on fully manual annotation (Gold-only) at equal size (522 notes)?

**Data scaling.** Does adding more hybrid data (Gold+Hybrid, 2,571 notes) improve extraction beyond either single-source model?

**Quantization. Do FP8** and NVFP4 quantization preserve the quality of the BF16 model within a prespecified margin while reducing memory and cost?

### 1.1 Related work

Medication extraction is a long-standing clinical NLP task, from the i2b2 2009 medication challenge (Uzuner et al., 2010) to the 2018 n2c2 track that added reasons for use and adverse drug events (Henry et al., 2020), and recent work compares transformer encoders on the 2022 n2c2 medication event task (Abdul-Quddoos et al., 2025). These systems depend heavily on the note source: domain-specific fine-tuning substantially improved Med7 when it was transferred from US ICU records to UK mental-health notes (Kormilitzin et al., 2021), so extractors usually need adapting to the records they will be used on. Large language models make this adaptation more practical, through few-shot prompting (Agrawal et al., 2022) and local fine-tuning of open medical models such as MedGemma (Sellergren et al., 2025) with parameter-efficient methods (Hu et al., 2022; Dettmers et al., 2023).

The constraint then shifts from model capability to two practical costs: producing training labels and serving the resulting model at scale. On the first, LLM-drafted labels can reduce annotation burden in general text annotation (Gilardi et al., 2023) and in medical information extraction while maintaining accuracy (Goel et al., 2023), and LLM-generated weak labels can train clinical models when few gold notes are available (Hsu and Roberts, 2024). Reviewers who correct machine suggestions may over-rely on them, however (Goddard et al., 2012), so the quality of such labels needs to be tested directly.

On the second, weight quantization (Dettmers et al., 2022; Frantar et al., 2023; Lin et al., 2024) and low-precision formats such as FP8 (Micikevicius et al., 2022) and NVFP4 (NVIDIA, 2025) reduce memory and cost, and a study of 12 LLMs on eight biomedical datasets reported up to 75% lower GPU memory with largely preserved performance (Zhan et al., 2025). That evidence rests mainly on benchmark accuracy, and the NVFP4 work concerns pretraining, so it does not show whether quantization preserves the exact, field-level output that structured extraction needs. Our study addresses both costs for an 8-field medication extractor on clinical notes. We ask whether expert-reviewed, LLM-generated labels can replace fully manual labels for fine-tuning, whether additional, cheaper labeled data improves the model further, and whether FP8 and NVFP4 quantization preserve per-field quality. We answer these with paired comparisons on held-out expert-annotated notes and a non-inferiority framework (Piaggio et al., 2012).

## 2. Data and annotation

### 2.1 Sources, de-identification, and note selection

Notes came from NeuroBlu, a neuropsychiatric real-world data platform that aggregates EHR data from more than 40K+ US care sites from a total cohort of 600M+ notes across 49M+ patients. Notes were de-identified by named entity recognition with surrogate replacement under HIPAA Expert Determination.

## 2.2 Output schema

The model returns a JSON list with one object per drug mentioned with eight fields: drug, dosage, route, frequency, temporal_status, changed_drug_status, change_reasons and side_effects (duration was also annotated but is rare and is not evaluated here). Text fields are verbatim spans; temporal_status (current, past, future) and changed_drug_status **(stopped, increased, decreased, switched from this drug to other drug(s), switched to this drug from other drug(s)**) come from fixed label sets. Field definitions are given in Appendix A (Table A1).

## 2.3 Gold and Hybrid sets

Because medication changes and side effects are sparse, notes were selected with a keyword filter of drug names focusing on antipsychotics and antidepressants to make sure that the selected notes are informative to the model and support model learning.

Psychiatric notes are often long and mention many medications. Extracting all of them in one pass produces long outputs that are hard to check against the source text and hard for annotators to review. We therefore split each note into chunks using LangChain's recursive character text splitter (1,500 characters, 20-character overlap). The splitter breaks at paragraph, then line, then word boundaries where possible. Each chunk served as one training or evaluation example.

The Gold dataset comprises 778 notes annotated manually by 4 annotators without LLM assistance. The Hybrid dataset comprises 2,926 notes for which an LLM produced draft annotations, and experts then reviewed and corrected every field.

Notes were parsed into chunks and split 70:30 by chunk count, grouped by note ID so that no note appears in both training and test sets. Because notes vary in length, splitting by chunks keeps the amount of text balanced. The 778 Gold notes gave 1,015 chunks (711 train, 304 test; the test chunks come from 256 notes). The 2,926 Hybrid notes gave 3,846 chunks (2,687 train, 1,159 test; test chunks come from 877 notes). Gold-only and Hybrid-only were each trained on 522 notes. Gold+Hybrid was trained on 2,571 notes combining both sources. The comparison between them (objectives 1 and 2) was scored on the Gold test set (304 chunks), which has fully manual expert labels. The quantization comparison (objective 3) used the combined Gold and Hybrid test sets (1,463 chunks from 1,133 notes), because the 304-chunk Gold set alone gave confidence intervals too wide to judge BF16, FP8 and NVFP4 against the margin.

## 2.4 Annotation workflow

Medication extraction is harder to annotate than standard named entity recognition, because each chunk can mention several drugs, each with eight attributes (dosage, route, frequency, duration, temporal status, changed drug status, change reasons and side effects). Span-based annotation tools proved slow for filling in this many linked fields, so we built a custom interface (Appendix B). It shows one chunk at a time, with each drug displayed as an editable card holding all its attributes. In the hybrid arm, cards were pre-filled with a draft from Claude Opus 4.6 (Anthropic; accessed via Amazon Bedrock) using few-shot prompting. The prompt contained 1 or 2 annotat-ed examples per field and the field definitions, and the examples were drawn from the same source corpus and were not restricted to the training notes, but none came from the test sets. Expert reviewers checked and corrected every field. In the gold arm, annotators started from an empty interface. Changes were saved automatically.

Four annotators each labeled a separate set of notes, and 20% of notes were double-annotated by two fixed pairs to measure agreement; disagreements were adjudicated by a clinician, whose decision was final. All annotators worked from shared initial guidelines, which were refined in iterative sessions where edge cases and adjudicated decisions were discussed, so that later annotations followed the same conventions. Krippendorff's $\alpha$ ranged from 0.70 to 0.75 across fields.

The 778 Gold notes were annotated by 4 annotators in 4 weeks (about 195 notes per week). The 2,926 Hybrid notes, pre-annotated by the LLM with evidence spans highlighted and then reviewed and corrected by the annotators, were completed in the same 4 weeks (about 732 notes per week), about 3.8 times the throughput. These are descriptive figures. No statistical test was applied and per-note time was not measured.

## 2.5 Data profile

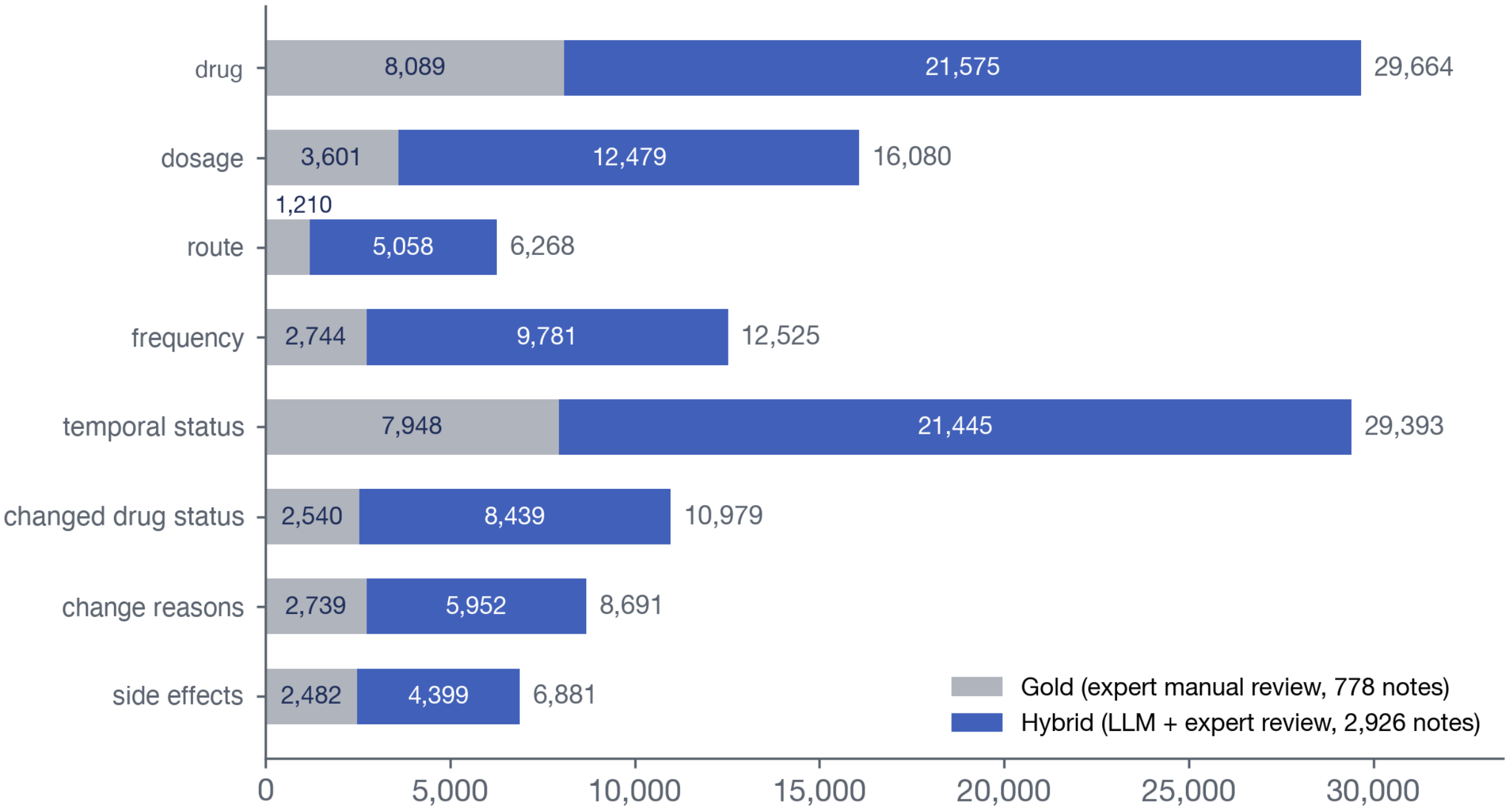

**Figure 1.** Number of annotated entries per field for the Gold (expert manual review) and Hybrid (LLM pre-annotation plus expert review) sets (3,704 notes in total). Each count is a unique extracted JSON record. Counts are not deduplicated by drug name, because the same drug can occur in several records with different dosage, route, frequency or temporal status. Gold and Hybrid counts sum to the total at the end of each bar.

Across the 3,704 annotated notes the two sets contain 120,481 field entries (Gold: 31,353 from 778 notes; Hybrid: 89,128 from 2,926 notes). Drug is a mandatory field, so it has the highest count (29,664 entries), followed by temporal status (29,393). Counts for the enumerated fields (temporal status and changed drug status) exclude null values. Route is the least frequent field (6,268 entries). Per note, the Gold set has more entries than the Hybrid set for most fields (for example 10.4 against 7.4 drug entries and 3.5 against 2.0 change reasons per note), with route the exception (1.6 against 1.7).

# 3. Methods

## 3.1 Fine-tuning setup

We fine-tuned MedGemma-27B-text-it (Sellergren et al., 2025) with QLoRA (Dettmers et al., 2023), training LoRA adapters (Hu et al., 2022) on a 4-bit NF4-quantized base model on a single GPU. Adapters (rank 8, $\alpha = 16$, dropout 0.05) were applied to all attention (q, k, v, o) and MLP (gate, up, down) projections. Training used the supervised fine-tuning trainer in TRL (von Werra et al., 2020), with loss computed only on the output; prompt and note tokens were masked.

We trained for 3 epochs with a learning rate of 2e-4, a cosine schedule and 7 warmup steps. The per-device batch size was 1 with 8 gradient accumulation steps, which gives an effective batch size of 8. The maximum sequence length of 8,192 tokens was decided based on the average token length of the output tokens. We saved a checkpoint every 50 steps, kept the last 3, and used a fixed random seed. All the training arms used exactly the same settings. All three training arms were run on one RTX PRO 6000S GPU (96 GB VRAM).

## 3.2 Inference and structured output

We served the merged weights with vLLM (Kwon et al., 2023) on a single GPU (tensor parallel size 1), with a 32,768-token context window, up to 32 concurrent sequences, 92% GPU memory utilization and prefix caching. Prefix caching lets vLLM reuse the system prompt shared by all requests, which was the same prompt used in training (Appendix C). The key-value (KV) cache was kept in default precision, with KV-cache quantization disabled, for all runs. Generation was capped at 16,384 new tokens per chunk to avoid truncating long outputs. We used greedy decoding (temperature 0) to remove sampling variation from comparisons between training arms.

To ensure every output was usable downstream, we wrapped the model in DSPy (Khattab et al., 2024) and validated replies against the output schema (Section 2.2, Appendix A). Replies were stripped of markdown code fences, parsed as JSON and checked with Pydantic. A reply passed only if it was valid JSON and every record contained all fields with the correct types. Failed replies were retried up to three attempts in total: the first at temperature 0, later ones slightly at high temperature (the DSPy default for retries). Chunks that failed all attempts were kept and scored as having no predictions, so failures counted against performance. We report JSON validity, the share of chunks that passed validation within the three attempts; the remaining chunks are the failed attempts, those that failed all three.

### 3.3 Quantization variants

Quantization reduces memory and speeds up inference by storing weights in fewer bits. In bf16, the weights of a 27B-parameter model need about 50 GB of GPU memory; FP8 roughly halves this and NVFP4 reduces it to about a third (Figure 2). The savings let the model run on smaller GPUs, free memory for the key value cache so more chunks can be processed at once, and allow faster low-precision arithmetic on supported hardware. The risk is lost accuracy from rounding, which quantization methods limit with scale factors and by keeping sensitive layers in higher precision (Micikevicius et al., 2022).

All three variants came from the same model: the LoRA adapter merged into the bf16 base, which served as the unquantized reference. Model variant 1-FP8 used llm-compressor's FP8_DYNAMIC scheme (vLLM Project, 2024), with fixed per-channel weight scales and per-token activation scales computed at inference, so no calibration was needed. Model variant 2-NVFP4 (NVIDIA, 2025) requires precomputed activation scales, so we calibrated on 256 training chunks (fixed seed) formatted exactly as in fine-tuning. In both variants, lm_head and embeddings stayed in bf16 and all other linear layers were quantized. All three models used identical inference settings, including an unquantized KV cache and the same test set, and were compared on extraction quality, JSON validity, model size and inference time (Figure 2).

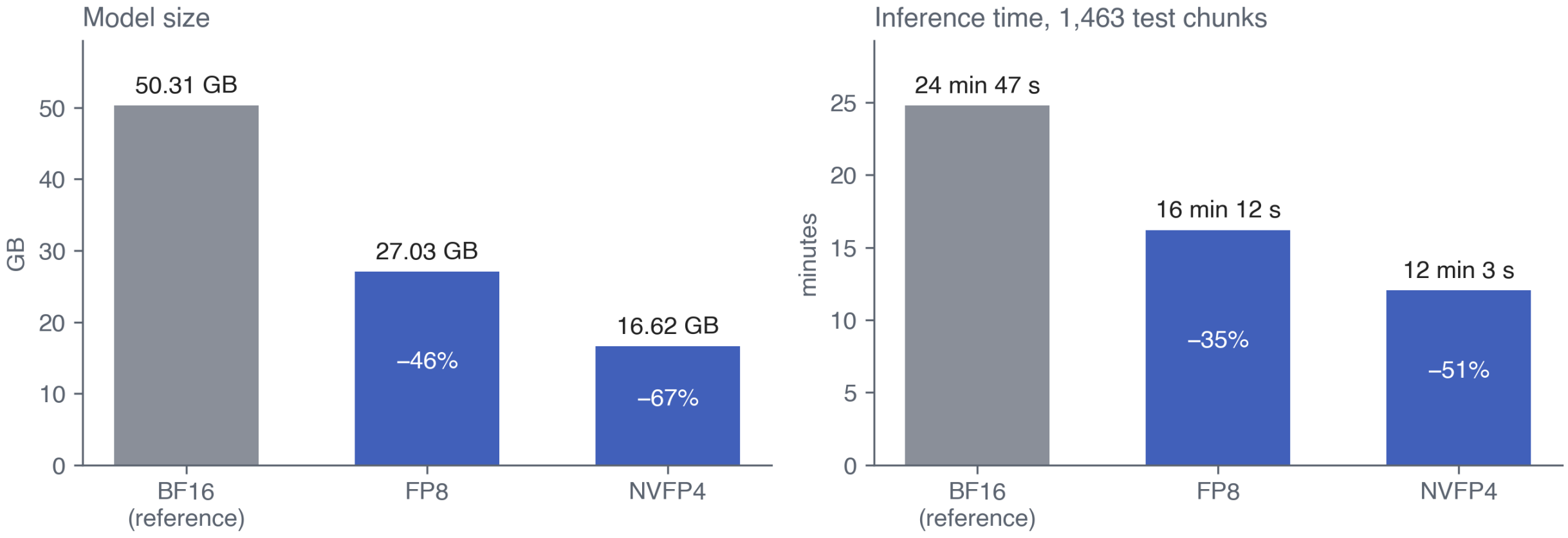

**Figure 2.** Model size and inference time on the 1,463-chunk test set for the unquantized BF16 model and its FP8 and NVFP4 variants.

### 3.4 Metrics

**Drug matching:** We scored each model's output against the gold annotations for the same note chunk. Precision, recall and F1 were computed from true positives (TP), false positives (FP) and false negatives (FN). A drug was counted as correct if the model found it, and a drug the model missed or made up counted as an error. Because the same drug can be written in several ways, we first matched drug names after harmonizing them. Brand and generic names given together (for example "Dolo (Paracetamol)") were linked, so they match "paracetamol". Words in brackets that only describe the form, such as "oral" or "extended release", were ignored. This stops different drugs, such as two extended-release products, from being merged by mistake. If the same drug appeared more than once in a chunk, entries were paired one-to-one by choosing the pairing with the most matching fields. Entries with no drug name were ignored.

**Single-value fields (dosage, route, frequency, temporal status, changed drug status):** For a matched drug, each of these fields was compared with the gold value after normalization. If both were empty ("none", "null", "not specified" and similar), nothing was counted. If only one side had a value, it counted as an FP or an FN. If both had a value and they differed, it counted as one FP and one FN. For route and frequency, we mapped common abbreviations and wordings to one standard form, so "BID", "2 times a day" and "twice daily" all become "twice daily", and "PO" and "by mouth" become "oral". Abbreviations that are also common English words (such as "IT" or "PR") were expanded only when they were the whole value in capitals. Route and frequency values that still differed after normalization were accepted if their text similarity was at least 0.80. (“was given for 7 days every eve”, “7 days every evening”). Dosage was compared on its numbers only, so "50 mg" and "50mg" match and "5 mg" and "50 mg" do not; units were ignored since space and special characters were affecting the score.

Temporal status and changed drug status were compared by exact match as these are enums.

**List fields (change reasons, side effects):** Change reasons and side effects are free text, so exact matching is too strict: "nausea" and "feeling nauseous" mean the same thing, and change reasons vary widely in length ("she complained every morning that it gave her morning sickness" vs "morning sickness"). We therefore encoded each item with BioLORD-2023-S (Remy et al., 2024) and compared items by cosine similarity. Gold and predicted items were paired one-to-one using the Hungarian algorithm (Kuhn, 1955). A pair counted as a true positive if its similarity was at least 0.7. This threshold follows the double-annotated notes, where matched items from two annotators had a mean similarity of 0.70 to 0.75. Unmatched gold items counted as false negatives and unmatched predictions as false positives.

**Entity-level F1 per field and the scoring scope:** Drug, dosage, route, frequency and temporal status are reported end to end , so a missed drug counts against every field attached to it. Changed drug status, change reasons and side effects are reported given that the drug was found, so that missed drugs do not lower these scores through drug recall; our aim here is the correctness of the attribute attached to an extracted drug. JSON validity is the share of outputs that parse and comply with the schema.

### 3.5 Statistical analysis

For each pair of models we estimated the difference in F1 (candidate minus reference) with a paired bootstrap over notes: 10,000 resamples with replacement, with the same resampled notes applied to both models with the same seed, and a 95% percentile interval. We tested three pre-specified comparisons. Hybrid-only was compared with Gold-only at equal training size (522 notes each) for non-inferiority, and Gold+Hybrid (2,571 notes) was compared with Gold-only and Hybrid-only for superiority. FP8 and NVFP4 were each compared with BF16 for non-inferiority on the combined test set (1,133 notes). A model was called “as good as” (non-inferior) if the lower bound of its interval was above −3 F1 points, and superior if the lower bound was above 0. A two-sided 95% interval is equivalent to a one-sided 97.5% test. The margin was prespecified at 3 F1 points; a margin of this size has been used a priori in other LLM non-inferiority studies (Aykut et al., 2026). We did not adjust for testing eight fields, so field-level verdicts are exploratory.

## 4. Results

### 4.1 Label quality: Hybrid-only versus Gold-only (objective 1)

Both models were trained on 522 notes and scored on the same 256-note Gold test set (304 chunks). Drug, dosage, route, frequency and temporal status are scored end to end; changed drug status, change reasons and side effects are scored given the drug was found.

| Field | Gold-only F1 | Hybrid-only F1 | Gain (F1 difference, points) |
| --- | --- | --- | --- |
| drug | 0.869 | 0.875 | +0.6 |
| dosage | 0.848 | 0.838 | −1.0 |
| route | 0.758 | 0.785 | +2.6 |
| frequency | 0.820 | 0.798 | −2.2 |
| temporal status | 0.793 | 0.813 | +1.9 |
| changed drug status | 0.569 | 0.752 | +18.2 |
| change reasons | 0.482 | 0.705 | +22.3 |
| side effects | 0.837 | 0.880 | +4.3 |
| JSON validity (% of chunks) | 97.7 | 100 | +2.3 |

**Table 1.** Entity-level F1 per field for the Gold-only and Hybrid-only models on the Gold test set (256 notes, 304 chunks). Gain is Hybrid-only minus Gold-only in F1 points, computed from unrounded scores.

The Hybrid-only model scored clearly higher on the fields that depend on reading the context around a drug. Changed drug status rose from 0.569 to 0.752 and identifying that a change reason exists rose from 0.482 to 0.705. Side effects were higher by a smaller amount (0.837 to 0.880). The other fields were close. Drug detection (0.869 and 0.875), dosage (0.848 and 0.838), route (0.758 and 0.785), frequency (0.820 and 0.798) and temporal status (0.793 and 0.813) all differed by less than 3 points. Hybrid-only produced valid JSON for every chunk, against 97.7% for Gold-only (7 of 304 chunks failed to parse). Those chunks have no predictions, so they lower the Gold-only end to end scores.

### *Statistical comparison*

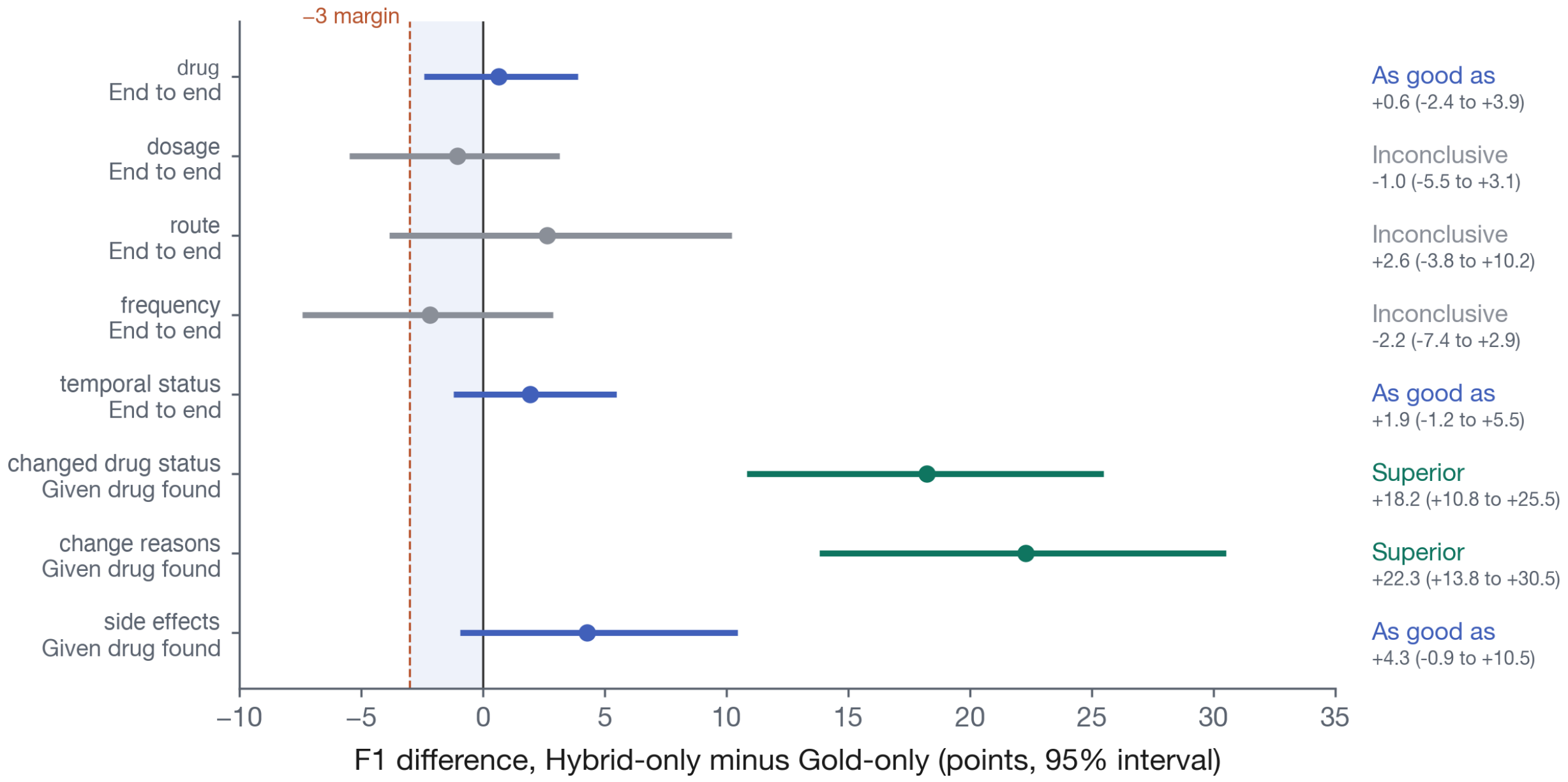

**Figure 3.** Difference in F1 between the Hybrid-only and Gold-only models for each field (Hybrid-only minus Gold-only), with the 95% interval from a paired bootstrap over the 256 test notes (304 chunks; 10,000 resamples). A dot to the right of 0 means Hybrid-only scored higher. The shaded band marks the non-inferiority margin of 3 points. Superior: the interval lies entirely above 0. As good as (non-inferior): the lower end is above −3, so any loss is within the 3-point margin. Inconclusive: the interval is too wide to decide.

Hybrid-only was superior to Gold-only for changed drug status (+18.2 points, 95% CI +10.8 to +25.5) and change reasons (+22.3, +13.8 to +30.5). It was as good as Gold-only (non-inferior, within the 3-point margin) for drug detection (+0.6, −2.4 to +3.9), temporal status (+1.9, −1.2 to +5.5) and side effects (+4.3, −0.9 to +10.5). For dosage (−1.0, −5.5 to +3.1), route (+2.6, −3.8 to +10.2) and frequency (−2.2, −7.4 to +2.9) the intervals were too wide to decide. No field was clearly worse: no interval lay entirely below the −3 margin.

## 4.2 Data scaling: Gold+Hybrid versus Gold-only and Hybrid-only (objective 2)

The Gold+Hybrid model was trained on 2,571 notes (the 522 Gold notes plus 2,049 Hybrid notes), about 4.9 times the 522 notes used for each single-source model. All three models were scored on the same Gold test set (256 notes, 304 chunks).

| Field | Gold-only F1 | Hybrid-only F1 | Gold+Hybrid F1 | Gain vs Gold-only | Gain vs Hybrid-only |
|---|---|---|---|---|---|
| drug | 0.869 | 0.875 | 0.912 | +4.3 | +3.7 |
| dosage | 0.848 | 0.838 | 0.903 | +5.5 | +6.6 |
| route | 0.758 | 0.785 | 0.838 | +8.0 | +5.4 |
| frequency | 0.820 | 0.798 | 0.860 | +4.1 | +6.3 |
| temporal status | 0.793 | 0.813 | 0.863 | +7.0 | +5.1 |
| changed drug status | 0.569 | 0.752 | 0.729 | +16.0 | −2.2 |
| change reasons | 0.482 | 0.705 | 0.702 | +22.0 | −0.3 |
| side effects | 0.837 | 0.880 | 0.903 | +6.6 | +2.3 |
| JSON validity (% of chunks) | 97.7 | 100 | 100 | +2.3 | 0.0 |

**Table 2.** Entity-level F1 per field for the Gold-only, Hybrid-only and Gold+Hybrid models on the Gold test set (256 notes, 304 chunks). Gain is Gold+Hybrid minus the comparator in F1 points, computed from unrounded scores.

Gold+Hybrid had the highest F1 on six of the eight fields: drug (0.912), dosage (0.903), route (0.838), frequency (0.860), temporal status (0.863) and side effects (0.903). On the two context fields, Gold+Hybrid and Hybrid-only scored almost the same: changed drug status 0.729 and 0.752, and change reasons 0.702 and 0.705. Both were far above Gold-only (0.569 and 0.482). Against Gold-only, Gold+Hybrid was 4 to 8 points higher on the extraction fields (drug, dosage, route, frequency, temporal status) and 7 points higher on side effects. Against Hybrid-only it was 4 to 7 points higher on drug, dosage, frequency and temporal status.

### *Statistical comparison*

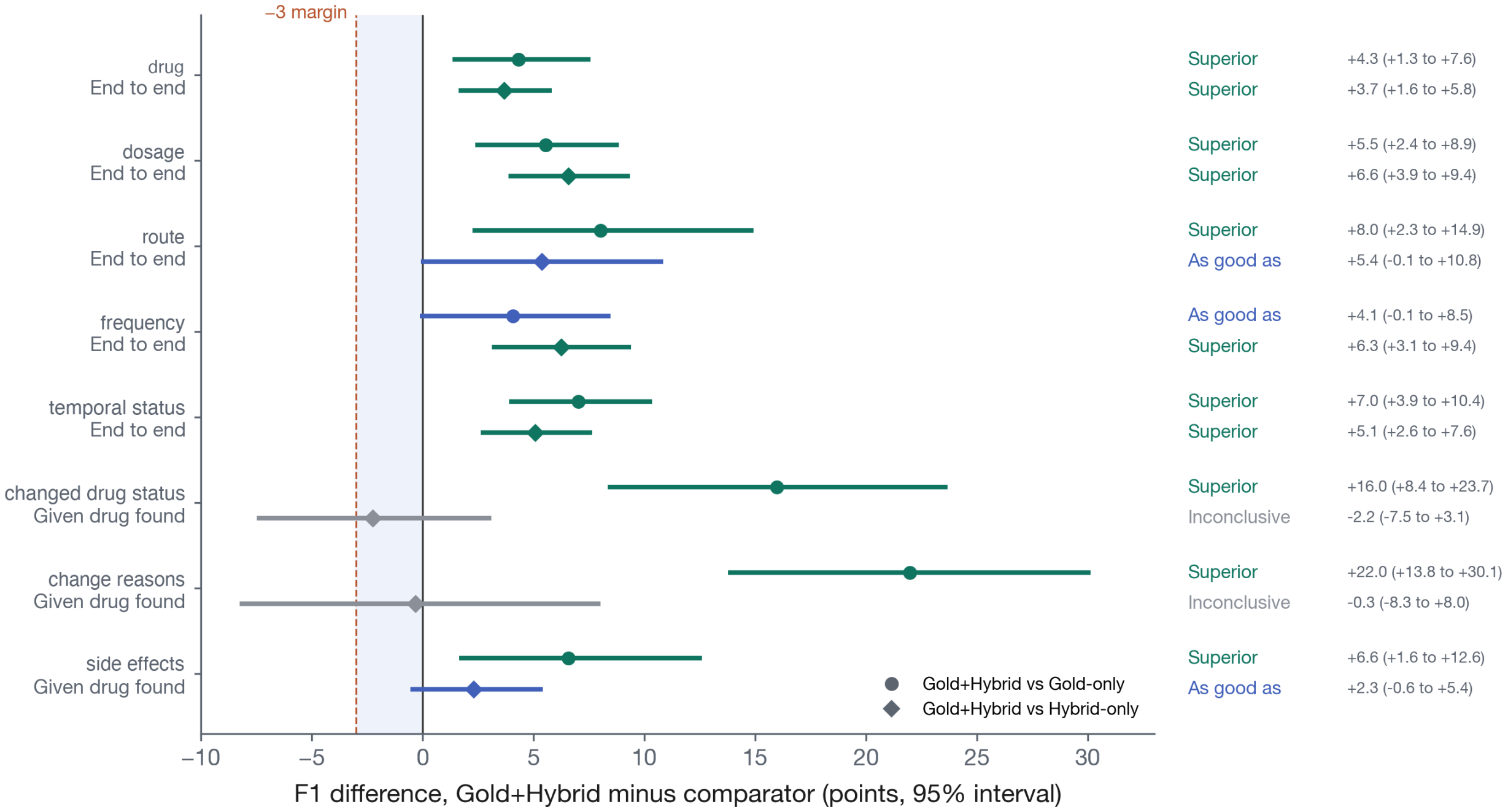

**Figure 4.** Difference in F1 between the Gold+Hybrid model and each single-source model (Gold+Hybrid minus comparator) for each field, with the 95% interval from a paired bootstrap over the 256 test notes (304 chunks; 10,000 resamples). Circles compare with Gold-only and diamonds with Hybrid-only. A mark to the right of 0 means Gold+Hybrid scored higher. The shaded band marks the non-inferiority margin of 3 points. Superior: the interval lies entirely above 0. As good as (non-inferior): the lower end is above −3. Inconclusive: the interval is too wide to decide.

Gold+Hybrid was superior to Gold-only on seven of eight fields: drug (+4.3, +1.3 to +7.6), dosage (+5.5, +2.4 to +8.9), route (+8.0, +2.3 to +14.9), temporal status (+7.0, +3.9 to +10.4), changed drug status (+16.0, +8.4 to +23.7), change reasons (+22.0, +13.8 to +30.1) and side effects (+6.6, +1.6 to +12.6). For frequency (+4.1, −0.1 to +8.5) it was as good as Gold-only, with an interval that just includes 0. Against Hybrid-only, Gold+Hybrid was superior for drug (+3.7, +1.6 to +5.8), dosage (+6.6, +3.9 to +9.4), frequency (+6.3, +3.1 to +9.4) and temporal status (+5.1, +2.6 to +7.6). It was as good as Hybrid-only for route (+5.4, −0.1 to +10.8) and side effects (+2.3, −0.6 to +5.4). For changed drug status (−2.2, −7.5 to +3.1) and change reasons (−0.3, −8.3 to +8.0) the comparison with Hybrid-only was inconclusive. The intervals are centered near 0 but are wide, and their lower ends lie below the −3 margin, so the data neither show a gain nor show that Gold+Hybrid is as good as Hybrid-only on these fields. No field was clearly worse than either single-source model: no interval lay entirely below the −3 margin.

## 4.3 Effect of quantization on Gold+Hybrid model quality: FP8 and NVFP4 versus BF16 (objective 3)

The Gold+Hybrid model was evaluated in BF16 (unquantized), FP8 and NVFP4. All three were scored on the same combined test set of 1,463 chunks from 1,133 notes: the 304 Gold-annotated chunks and 1,159 Hybrid-annotated chunks. The larger set was used because the 304-chunk Gold set alone gave intervals too wide to judge the quantized variants against the margin. Scoring scopes are those used for objectives 1 and 2. Model size and inference time are given in Figure 2: FP8 reduced model size by 46% and NVFP4 by 67%, and inference on the 1,463 chunks was 1.5 and 2.1 times faster, respectively.

| Field | BF16 F1 | FP8 F1 | NVFP4 F1 | Gain FP8 vs BF16 | Gain NVFP4 vs BF16 |
| --- | --- | --- | --- | --- | --- |
| drug | 0.838 | 0.837 | 0.823 | −0.1 | −1.4 |
| dosage | 0.828 | 0.828 | 0.807 | +0.0 | −2.1 |
| route | 0.811 | 0.809 | 0.807 | −0.2 | −0.4 |
| frequency | 0.789 | 0.787 | 0.770 | −0.2 | −1.9 |
| temporal status | 0.771 | 0.776 | 0.765 | +0.5 | −0.7 |
| changed drug status | 0.754 | 0.739 | 0.738 | −1.4 | −1.6 |
| change reasons | 0.692 | 0.691 | 0.649 | −0.1 | −4.3 |
| side effects | 0.897 | 0.891 | 0.890 | −0.5 | −0.6 |
| JSON validity (% of chunks) | 100 | 100 | 100 | 0.0 | 0.0 |

**Table 3.** Entity-level F1 per field for the Gold+Hybrid model in BF16, FP8 and NVFP4 on the combined test set (1,463 chunks from 1,133 notes). Gain is the quantized model minus BF16 in F1 points, computed from unrounded scores.

FP8 matched BF16 closely. F1 differed by at most 1.4 points on any field, and FP8 produced valid JSON for every chunk, as did BF16 and NVFP4. NVFP4 was lower than BF16 on most fields, mostly by less than 2 points. The largest drops were on change reasons (0.692 to 0.649), dosage (0.828 to 0.807) and frequency (0.789 to 0.770). Route, temporal status and side effects were within 1 point of BF16. Absolute F1 values on this combined test set differ from those in objectives 1 and 2, which used the 304-chunk Gold test set only (for example, BF16 drug F1 is 0.838 here), so scores are not directly comparable across objectives.

### *Statistical comparison*

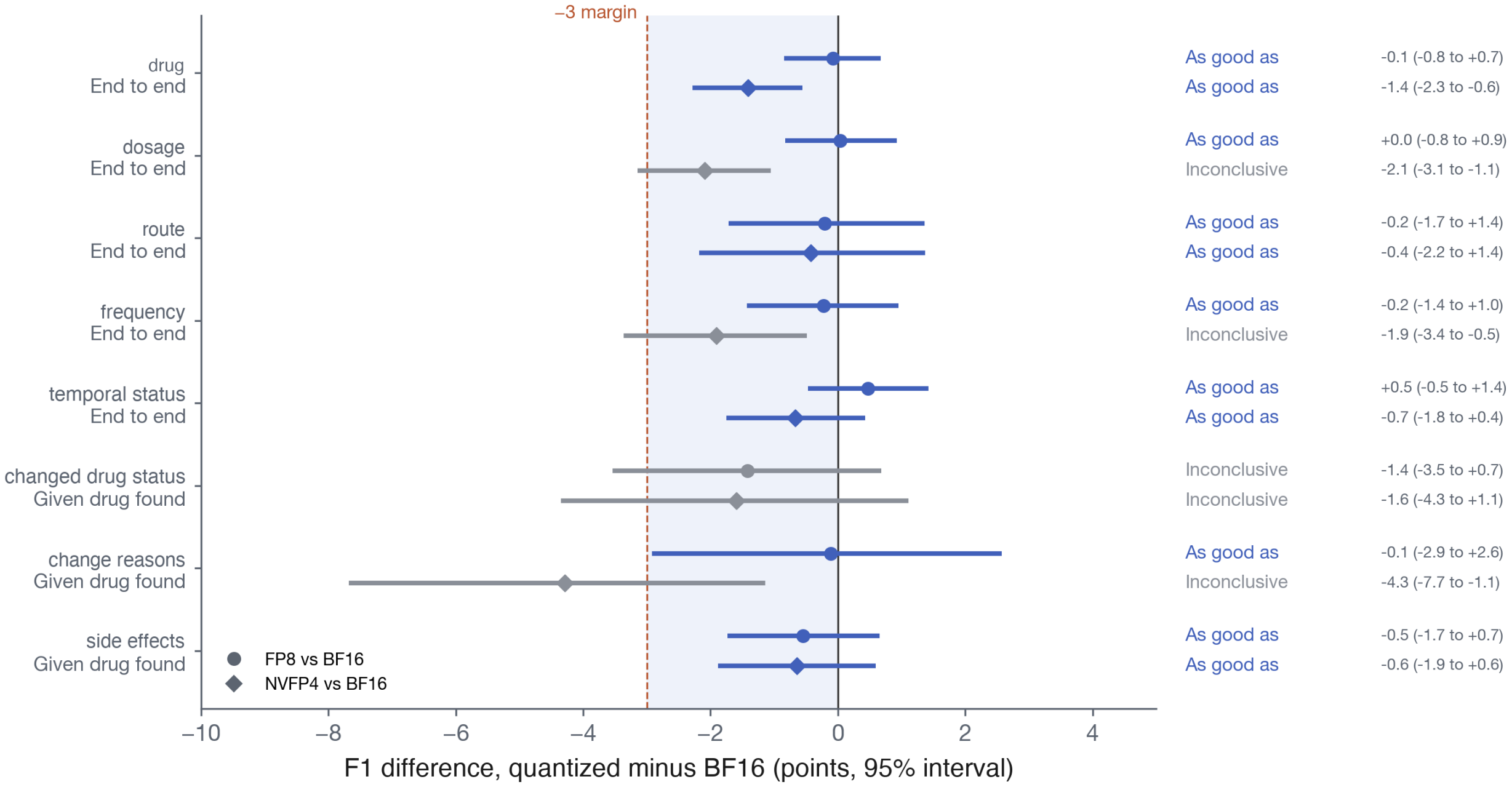

**Figure 5.** Difference in F1 between each quantized model and BF16 (quantized minus BF16) for each field, with the 95% interval from a paired bootstrap over 1,133 test notes (1,463 chunks; 10,000 resamples). Circles show FP8 and diamonds show NVFP4. A mark to the left of 0 means the quantized model scored lower. The shaded band marks the non-inferiority margin of 3 points. As good as (non-inferior): the lower end of the interval is above −3. Inconclusive: the interval is too wide to decide. No interval lies entirely below −3, so no field is classed as inferior.

FP8 was as good as BF16 on seven of eight fields, with differences between −0.5 and +0.5 points and intervals within about ±3 points. For changed drug status (−1.4, −3.5 to +0.7) the lower end of the interval was just past the margin, so the result was inconclusive. NVFP4 was as good as BF16 on four fields: drug (−1.4, −2.3 to −0.6), route (−0.4, −2.2 to +1.4), temporal status (−0.7, −1.8 to +0.4) and side effects (−0.6, −1.9 to +0.6). For drug the whole interval lies below 0, so a small loss is likely, but it is within the margin. NVFP4 was inconclusive on dosage (−2.1, −3.1 to −1.1), frequency (−1.9, −3.4 to −0.5), changed drug status (−1.6, −4.3 to +1.1) and change reasons (−4.3, −7.7 to −1.1). For dosage and frequency, the lower end was only just below −3. For change reasons the interval lies entirely below 0 with a point estimate of −4.3, so a real loss on this field is likely, although the upper end is above −3 and we cannot class it as inferior.

# 5. Discussion and limitations

## 5.1 Principal findings and conclusions

**Objective 1: label quality.** At equal size (522 notes), training on expert-reviewed LLM pre-annotations matched fully manual annotation and was never worse. Hybrid-only was superior for changed drug status (+18.2 F1 points, 95% CI +10.8 to +25.5) and change reasons (+22.3, 95% CI +13.8 to +30.5), as good as Gold-only for drug, temporal status and side effects, and inconclu-sive for dosage, route and frequency. The gain is largest where annotation depends on judgment. A likely reason is label consistency: in the manual labels, many past medication trials had no change status, although the guideline labels them "stopped", and the Gold-only model reproduced this (among drugs it found, it left the status empty on 342 of 656 gold "stopped" entries, a recall of 0.42, against 182 of 769 for Hybrid-only, a recall of 0.74). Change reasons exist only when a status exists, so the two fields fail together. These results suggest that expert-reviewed LLM pre-annotation is a promising alternative to fully manual annotation: at equal size it did not lower model quality and it improved the context-dependent fields, while annotation throughput was about 3.8 times higher (2,926 Hybrid notes in the 4 weeks taken for 778 Gold notes). Starting from a pre-filled draft may also reduce annotator effort and fatigue, although we did not measure this.

**Objective 2: more hybrid data.** Gold+Hybrid (2,571 notes) beat Gold-only on seven of eight fields and beat Hybrid-only on drug, dosage, frequency and temporal status. It showed no measurable gain over Hybrid-only on changed drug status and change reasons (−2.2 and −0.3), where the large gain over Gold-only was already present in Hybrid-only. These intervals are wide, so a modest gain cannot be ruled out, and the value of adding more hybrid data for context-dependent fields needs further investigation. Gold+Hybrid took about 8.4 hours to fine-tune, roughly 7 times longer than Gold-only (1h 8 min) and 5 times longer than Hybrid-only (1 h 45 min), for 4.9 times as many notes. This is a one-time cost and small compared with the weeks of expert annotation. We cannot separate the effect of data volume from the effect of the Hybrid labels, because the combined set has both more notes and more Hybrid labels.

**Objective 3: quantization.** FP8 was as good as BF16 on seven of eight fields (differences within ±1.4 points; changed drug status was inconclusive), while cutting model size from 50.31 GB to 27.03 GB and speeding inference 1.5 times. NVFP4 cut size to 16.62 GB and was 2.1 times faster but was as good as BF16 on only four fields, with the clearest loss on change reasons (−4.3, CI −7.7 to −1.1). Free-text fields are the most sensitive to 4-bit rounding, and every variant returns valid JSON for all chunks. FP8 is therefore the safer default; NVFP4 suits settings where memory or speed matters more than a small loss on the harder fields.

## 5.2 Limitations

**Scoring scope.** Drug, dosage, route, frequency and temporal status are scored end to end. Changed drug status, change reasons and side effects are scored only on drugs the model extracted. We chose this to judge whether these fields are attributed correctly to an extracted drug, without penalizing them for missed drugs. These scores therefore exclude the effect of drug recall and can be higher than their end-to-end equivalents.

**Test-set size.** The Gold test set has 256 notes (304 chunks), which gives wide intervals for dosage, route and frequency and leaves them inconclusive. Larger test sets would be better, but fully manual annotation is slow, and that limits the size. Intervals are not adjusted across the eight fields.

**Test-label independence.** The test set for objectives 1 and 2 is fully manual. The quantization test set also contains 1,159 Hybrid-labeled chunks (LLM draft plus expert review), which may favor a model trained on hybrid labels. Differences between precisions are measured on the same chunks and labels, so label source does not favor any precision, although absolute F1 values depend on the test labels.

**Label quality and annotator variability.** Context fields depend on judgment (Krippendorff's alpha 0.70 to 0.75 on the 20% double-annotated notes, which does not guarantee agreement on the rest). Reviewers started from the LLM's draft, so mistakes in that draft may occasionally have gone unnoticed. Such errors may be more repetitive than the scattered slips of fully manual annotation, and the model could learn them.

**One training run per model.** Each model was trained once, using the same random seed for all arms, so training variation is not quantified and the confidence intervals reflect test-set sampling only.

**Non-inferiority margin.** The 3-point margin was prespecified but rests on judgment and on margins used in other non-inferiority studies, not on clinical evidence or an empirical test of what loss matters for downstream use. A tighter margin could change some conclusions, particularly for NVFP4.

**Generalizability.** We tested one base model (MedGemma-27B) on English psychiatric notes from US care sites, for one task, medication extraction. The results may not hold for other models, languages, care settings or note types. Our scores also show how closely the output matches the labels, which is not the same as clinical correctness: a record can match a wrong label, and a clinically reasonable output can be marked wrong if it differs from the label.

## 6. Ethics, data and model availability

**Ethics.** This study was approved by WCG IRB, granted a waiver of HIPAA authorization (reference number: 1-1470336-1) and determined that research under the protocol was exempt from ongoing institutional review board oversight and informed consent requirements pursuant to 45 CFR § 46.104(d)(4). Clinical notes were de-identified in accordance with HIPAA Expert Determination standards before annotation and model development. LLM pre-annotation was performed through Amazon Bedrock, a HIPAA-eligible service, under a business associate agreement, and no data were used to train third-party models.

**Data availability.** The data supporting this study are proprietary and contain confidential information subject to applicable privacy, security, and regulatory requirements, including HIPAA where applicable. Therefore, the datasets are not publicly available. Access to the data may be subject to institutional authorization, data use agreements, and applicable regulatory restrictions.

**Model and code availability.** Not disclosable due to restrictions.

**Funding.** This work was funded by Holmusk Technologies, Inc.

**Author contributions.** DK: Conceptualization, Methodology, Analysis, Visualization, Writing-original draft. AG: Software, Investigation, Data curation. PSS: Writing - review and editing. MO: Methodology (annotation guidelines), Clinical Validation (adjudication), Supervision (clinical). LW and SD: Investigation (annotation), Methodology (guideline refinement). [DK, Deepali Kulkarni; AG, Amey Girdhari; PSS, Padmagirisan Sai Subramanian; MO, Mayowa Oyesanya; LW, Leslie Way; SD, Sarah Davison]

**Conflicts of interest.** Deepali Kulkarni, Amey Girdhari and Padmagirisan Sai Subramanian report a relationship with KKT Technologies Pte. Ltd. that includes employment and equity or stocks. Mayowa Oyesanya, Leslie Way and Sarah Davison report a relationship with Holmusk Technologies, Inc. that includes employment and equity or stocks.

**Use of generative AI.** Generative AI (Claude Sonnet, Anthropic) was used to assist with organizing and structuring the manuscript, improving academic writing, refining sentence structures, and enhancing the clarity of the presentation. All AI-generated suggestions were critically evaluated and revised by the authors. The scientific content, data analyses, results, interpretations, and conclusions were conceived, developed, and verified by the authors. The authors take full responsibility for the content and conclusions presented in this manuscript.

# Appendices

## **Appendix A.** Field definitions and permitted values

| Field | Definition | Clinical basis / Extraction rule if any | Normalization /post processing if any/edge cases |
| --- | --- | --- | --- |
| drug | The name of a medication the patient is prescribed, taking, or being given, as written in the note. | A null drug value is not acceptable. Each extracted drug is the anchor for the other fields defined in the table. | Normalization: YES. Lowercase the full mention. If brand + generic are given together (e.g., "Brand (generic)" or "generic (brand)"), split into brand name and generic name and retain the first name for mapping using simple regex logic. |
| dosage | The strength or quantity of drug administered per dose (e.g., 500 mg, 2mg/ml). (verbatim) | Range dosages ("5–10 mg") should be captured as a range object. | Normalization: NO. |
| frequency | How often the dose is administered (e.g., once daily, twice a day, every 6 hours, PRN). (verbatim) | Capture frequency only if mentioned separately from the route.<br>null if not mentioned | Normalization : YES. Abbreviations to be normalized- BID- twice a day, daily twice, 2 times a day. |
| route | The method/pathway of drug administration. (verbatim) | Use standardized route vocabulary (oral, IV, IM, subcutaneous, topical, inhalation, sublingual, rectal, transdermal, ophthalmic, otic). | Normalization- YES. Abbreviations- PO- Oral, by mouth- Oral etc. |
| temporal_status | The temporal status of the medication is relative to the note's reference time if mentioned or can be inferred from the language. Whether it is past, current or future.<br>(not a verbatim but inferred by the model) | Critical for distinguishing active medications from discontinued, historical, or planned ones.<br>null if no time reference is mentioned in the note. | Normalization -NO<br>Edge case: the status is decided by the meaning of the sentence, not by dates in the text. A drug mentioned only hypothetically is null.<br>Examples: "will consider starting quetiapine if symptoms persist" gives *null*, but "plan to start quetiapine next week" gives "*future*". |
| side_effects | Side effects, adverse events, reactions, or symptoms attributed to the drug. (verbatim) | Only capture effects the note links (directly or contextually) to the medication as a side effect or adverse event — not all symptoms in the note. No assumptions. List is empty if none is mentioned. | Normalization- NO<br>Edge case: a symptom that the note explicitly attributes to another cause is not captured as a side effect. Advisories about possible side effects (for example, "counselled on risk of weight gain") are not captured either. |
| changed_drug_status | Records whether and how a drug's treatment was changed, as stated in the note (stopped, switched, increased, decreased).<br>(not a verbatim model infers from the context) | Captures medication change events. Default is active or no change mentioned in the note. | Normalization-NO<br>Edge case: if no change is mentioned and the drug is simply listed as an active medication, the value is null. Example: "Patient takes sertraline 100 mg daily" gives changed_drug_status = null, but "sertraline was increased to 150 mg" gives "*increased*". |
| change_reasons | The clinical rationale given for the change in status (why a drug was stopped, increased, decreased, or switched) only if mentioned in the note. (verbatim) | Should be extracted only when explicitly stated or strongly implied in the same clause/sentence as the change. No assumptions, no extraction if not clear from the given text. | Normalization-NO<br>Edge case: a change reason is dropped if changed_drug_status is empty, because a reason only explains why the status changed. |

**Table A1.** Field definitions.

# **Appendix B.** Annotation interface

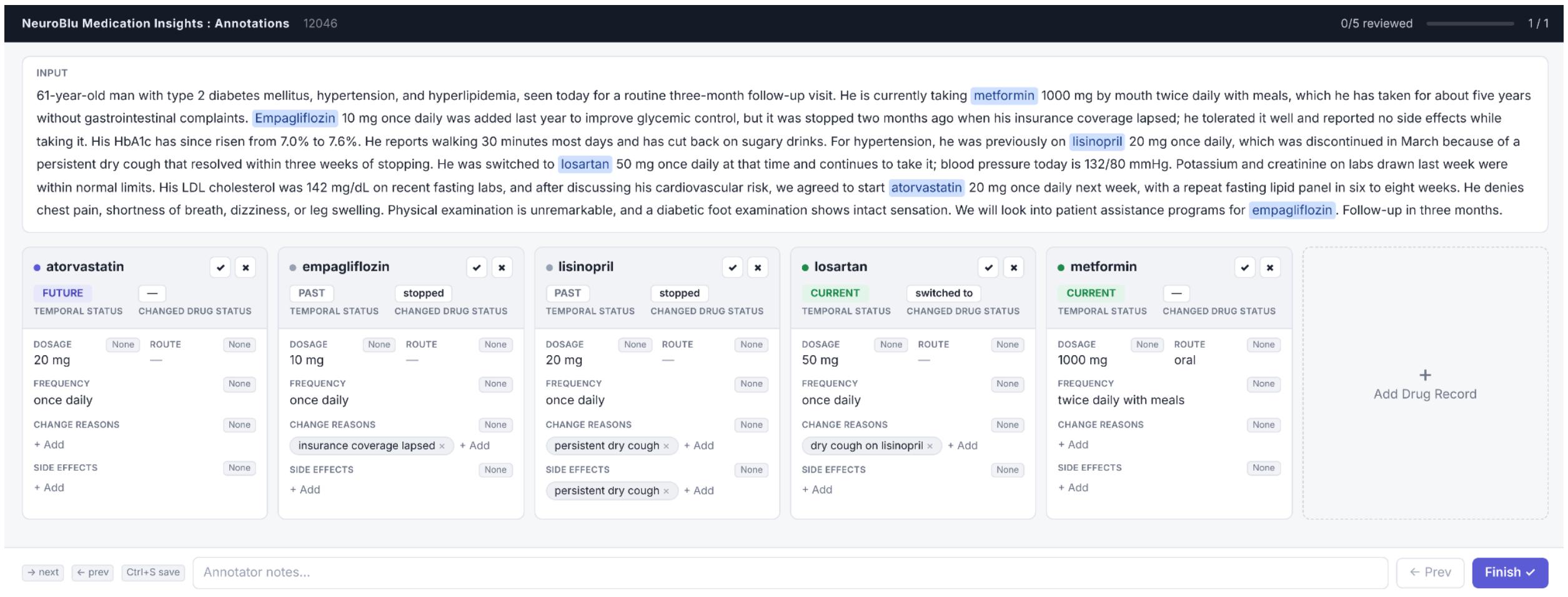

**Figure B1.** Annotation interface (note text is illustrative).

# **Appendix C.** Inference system prompt

```
You are a clinical NLP assistant that extracts prescribed or administered medications from psychiatric notes.
Never extract following as drug
- Food, beverages, or dietary items or supplements
- Non-pharmacological interventions (e.g., "CBT", "ECT", "physical therapy"), devices, procedures, or diagnostic tests
- Endogenous hormones, lab values, or any substance mentioned only as a diagnostic marker (e.g., "testosterone levels were low", "TSH elevated")
- Recreational or illicit substance use (e.g., "reports cocaine use", "history of heroin use")
- Any substance mentioned only in social/family/exposure history, or in allergy history without a treatment context
If no qualifying medications are found, return [].
## GENERAL RULES
- Each entry is ONE drug; never merge drugs into one entry.
- Free-text string fields (drug, dosage, route, frequency, duration) are verbatim from the text; null if not stated or unclear. Do not guess.
- Examples are illustrative, not exhaustive; apply each rule to equivalent phrasing.
## FIELD: drug (REQUIRED, never null or empty; omit the entry instead)
- The drug name only (max 100 characters), without dose, route, or surrounding words.
- For "Brand (generic)" or "generic (Brand)" extract the brand name.
## FIELD: temporal_status (ENUM: "current" | "past" | "future" | null)
Choose by meaning, not by the words or dates in the note:
## FIELD: changed_drug_status (ENUM: "stopped" | "decreased" | "increased" | "switched from this drug to other drug(s)" | "switched to this drug from other drug(s)" | null)
## FIELD: change_reasons
Verbatim, do not infer anything from the text, never paraphrased. Only when changed_drug_status is not null; otherwise [].
- Extract the reason that must be linked to changed_drug_status by an explicit causal phrase
## FIELD: side_effects
Side effects or adverse reactions the patient actually experienced from the drug (e.g., "dry mouth", "weight gain"). Exclude negated or absent ones (e.g., "denies nausea", "no tremor", "without sedation", "tolerating well, no EPS").
## OUTPUT
Return ONLY a valid JSON array, with no prose or markdown. Each entry:
{"drug": string, "dosage": string | null, "route": string | null, "frequency": string | null, "temporal_status": "current" | "past" | "future" | null, "changed_drug_status": "stopped" | "decreased" | "increased" | "switched from this drug to other drug(s)" | "switched to this drug from other drug(s)" | null, "change_reasons": list, "side_effects": list}
```